\documentclass[letterpaper, 10 pt, conference]{ieeeconf}  

\IEEEoverridecommandlockouts                              

\usepackage{graphics} 
\usepackage{epsfig} 
\usepackage{amsmath} 
\usepackage{amssymb}  

\usepackage{cite}

\usepackage[normalem]{ulem}
\usepackage{picinpar}
\usepackage{url}
\usepackage{soul}
\usepackage{pifont}
\usepackage{color}
\usepackage{alltt}
\usepackage{hyperref}
\usepackage{siunitx}
\usepackage{breakurl}
\usepackage{epstopdf}
\usepackage{pbox}
\usepackage{threeparttable}
\usepackage{graphicx}
\usepackage{bm} 
\usepackage{adjustbox}
\usepackage{booktabs}
\usepackage[utf8]{inputenc}
\usepackage{textcomp}
\usepackage{multirow}
\usepackage{multicol}
\usepackage[table,xcdraw]{xcolor}
\usepackage{makecell}
\usepackage{xcolor}

\title{\LARGE \bf
AdaFF-SLAM: Dense Monocular SLAM with Adaptive\\ Feed-forward Mapping
}

\author{Lipu Zhou$^{*}$, Yaoyun Kang, Shengkai Sun, Junxiang Pang
\thanks{*Corresponding author}
\thanks{The authors are with the Key Laboratory of Precision
Opto-Mechatronics Technology, Ministry of Education, Beijing 100191, China, and also with the School of Instrumentation and Optoelectronic Engineering, Beihang University, Beijing 100191, China (e-mail: \{zhoulipu, kangyaoyun, SY2617302, pangjunxiang\}@buaa.edu.cn).}%
}

\begin{document}

\maketitle


\begin{abstract}
Dense monocular simultaneous localization and mapping (SLAM) is a fundamental problem in robotics. Recent advances in feed-forward models (FFMs) have demonstrated remarkable capabilities in dense geometric reconstruction, opening up new possibilities for dense monocular SLAM. Typically, existing methods sequentially apply pre-trained FFMs to arriving images. The domain gap between training data and target scenes may degrade geometric prediction accuracy, while discrepancies across successive predictions may undermine the global consistency of the reconstructed map. To address these challenges, we propose AdaFF-SLAM, a dense monocular SLAM framework that performs online adaptation of an FFM to improve the accuracy and global consistency of dense reconstruction. Specifically, we leverage known camera intrinsics, together with camera poses and sparse 3D landmarks estimated by a sparse visual SLAM system, to provide geometric supervision for FFM adaptation. We further employ low-rank adaptation (LoRA) to enable parameter-efficient online fine-tuning. Our framework consists of three modules: (1) a sparse SLAM module, which provides real-time camera pose estimation and sparse 3D reconstruction; (2) a local dense mapping module, which employs the adapted FFM to efficiently generate dense local maps for downstream robotic tasks; and (3) an FFM adaptation module, which progressively refines the FFM to improve the global consistency and geometric accuracy of the reconstructed map. To the best of our knowledge, AdaFF-SLAM is the first framework to exploit sparse visual SLAM estimates for online adaptation of FFMs in dense monocular SLAM. Extensive experiments demonstrate that AdaFF-SLAM outperforms state-of-the-art methods in terms of geometric reconstruction quality. Our code will be available.

\end{abstract}

\section{INTRODUCTION}
Dense monocular simultaneous localization and mapping (SLAM) is a fundamental task in robotics that jointly estimates camera poses and reconstructs dense geometry of the environment. It plays an important role in downstream applications, such as obstacle avoidance, autonomous navigation, augmented reality, and virtual reality \cite{slam-handbook}.

\begin{figure}[!t]
\centering
\includegraphics[width=0.48\textwidth]{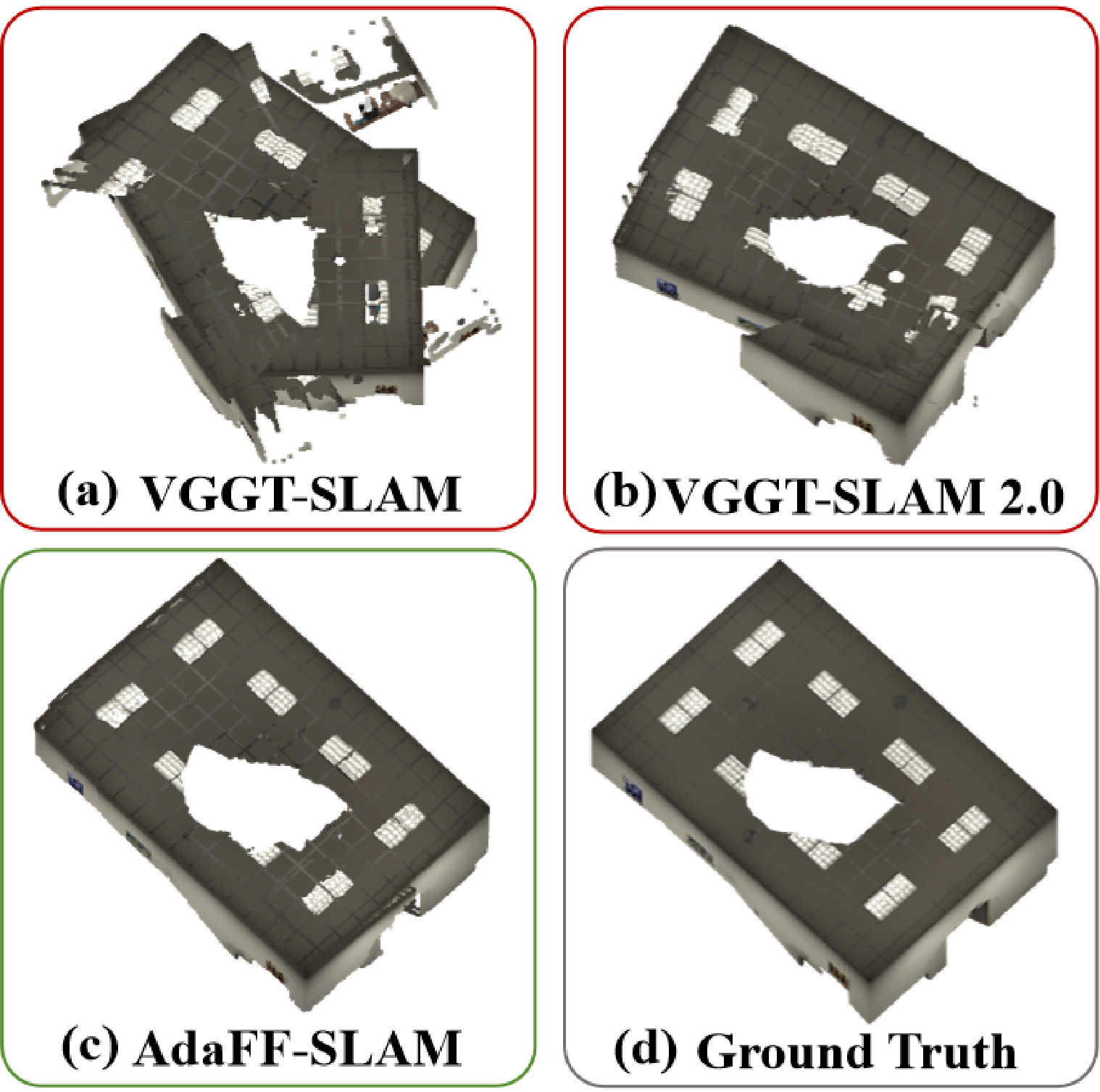}
\caption{Motivation and qualitative comparison on the ICL-NUIM dataset\cite{icl-nuim}. (a)–(b) VGGT-SLAM\cite{vggt-slam} and VGGT-SLAM~2.0\cite{vggt-slam2.0} suffer from local geometric prediction errors and global inconsistencies in the reconstructed map. (c) Through online FFM adaptation, AdaFF-SLAM generates a more accurate and globally consistent reconstruction. (d) Ground truth.}
\label{fig:teaser}
\end{figure}

Traditional sparse monocular SLAM systems\cite{orb-slam,orb-slam2,orb-slam3} estimate camera poses and reconstruct 3D landmarks through feature matching and geometric optimization, but lack a dense representation of the environment. Early dense monocular SLAM systems, such as DTAM\cite{dtam}, enable dense reconstruction but rely heavily on scene texture. With the development of deep learning, methods such as CodeSLAM\cite{codeslam} and DROID-SLAM\cite{droid-slam} improve the robustness of tracking and dense mapping. More recently, the emergence of feed-forward models (FFMs), such as DUSt3R\cite{dust3r}, MASt3R\cite{mast3r}, VGGT\cite{vggt}, and Depth Anything 3\cite{depth-anything3}, has demonstrated remarkable capabilities in dense 3D reconstruction by directly predicting scene geometry from images, opening up new possibilities for dense monocular SLAM.

Building on these advances, recent studies have explored different ways of integrating FFMs into monocular SLAM systems. MASt3R-SLAM\cite{mast3r-slam} leverages the two-view 3D reconstruction priors of MASt3R for both tracking and mapping. VGGT-SLAM\cite{vggt-slam} and VGGT-SLAM~2.0\cite{vggt-slam2.0} extend the multi-view reconstruction capabilities of VGGT to long sequences through incremental submap-based mapping. HyVGGT-VO\cite{hyvggt-vo} first introduces a tightly coupled system that incorporates an FFM with a sparse visual odometry. ScaRF-SLAM\cite{scarf-slam} decouples the FFM from pose estimation, thereby allowing it to focus on dense mapping. LingBot-Map\cite{lingbot-map} introduces geometric context attention to achieve efficient streaming reconstruction. Despite adopting different strategies to integrate FFMs into SLAM systems, existing methods typically rely on pre-trained model weights to sequentially predict geometry from incoming images, which presents two major limitations. First, since the model parameters are fixed during online mapping, pre-trained FFMs may generalize poorly to unseen environments, resulting in inaccurate predictions. Second, dense point clouds predicted by FFMs from consecutive images may be geometrically inconsistent with each other, degenerating the global consistency of the reconstructed map. As illustrated in Fig.~\ref{fig:teaser}, these limitations result in inaccurate local reconstructions and inconsistencies in the integrated global map.

To address the above limitations, we present AdaFF-SLAM, a dense monocular SLAM framework that performs online FFM adaptation to improve the geometric accuracy and global consistency of dense mapping. Specifically, our framework leverages geometric information from classical 3D vision techniques as supervision signals and employs low-rank adaptation (LoRA)\cite{lora} to achieve efficient online refinement of FFMs. To the best of our knowledge, this paper presents the first dense monocular SLAM framework that leverages geometric information derived from a sparse SLAM system to adapt an FFM online. Our main contributions are summarized as follows.

\begin{itemize}
\item We present AdaFF-SLAM, a dense monocular SLAM system combining three modules: a sparse SLAM module for real-time pose and sparse 3D landmark estimation, a local dense mapping module using the adapted FFM for efficient local reconstruction, and an FFM adaptation module that progressively refines the FFM to improve geometric accuracy and global consistency.


\item We introduce a novel online adaptation framework for FFMs that utilizes estimated camera poses and 3D landmarks from a sparse visual SLAM system, together with known camera intrinsics, as supervision signals. LoRA is also employed for efficient online fine-tuning.

\item Extensive experiments demonstrate that our method outperforms existing state-of-the-art (SOTA) methods in terms of geometric reconstruction quality. Compared with the strongest baseline methods, AdaFF-SLAM reduces the average chamfer distance (CD) by 16.75\% and 38.14\%, while improving the average F1-score by 16.20\% and 18.18\% on Replica and ICL-NUIM. 
\end{itemize}


\section{Related Work}
\subsection{Classical Monocular SLAM}

Classical sparse monocular SLAM systems jointly estimate camera poses and 3D landmarks. Early approaches range from filter-based state estimation \cite{monoslam} to feature-based multi-view geometric optimization \cite{orb-slam,orb-slam2,orb-slam3}. More recent learning-based methods, such as DPVO\cite{dpvo} and DPV-SLAM\cite{dpv-slam}, combine learned optical flow networks to establish cross-view correspondences. However, these methods fail to reconstruct dense scene geometry.

In contrast, dense monocular SLAM aims to jointly estimate camera poses and reconstruct dense scene geometry. Early methods, such as DTAM\cite{dtam}, exploit photometric consistency to recover dense scene geometry. To improve the robustness of tracking and mapping, subsequent methods incorporate learning-based priors into SLAM systems. Based on convolutional neural network (CNN), CNN-SLAM\cite{cnn-slam} leverages predicted depth maps to provide dense geometric cues. CodeSLAM\cite{codeslam} and DeepFactors\cite{deepfactors} exploit compact latent representations to model scene geometry and jointly optimize them with camera poses. DROID-SLAM\cite{droid-slam} further adopts a recurrent update network and performs dense bundle adjustment to iteratively refine camera poses and per-pixel depth estimates.

\subsection{Monocular SLAM with FFMs}

Recent advances in FFMs, such as DUSt3R\cite{dust3r}, MASt3R\cite{mast3r}, VGGT\cite{vggt}, and Depth Anything 3\cite{depth-anything3}, have demonstrated remarkable capacities in dense 3D reconstruction. These models predict camera poses and intrinsics, together with dense geometry, from images. Building on the two-view reconstruction priors of FFMs, MASt3R-SLAM\cite{mast3r-slam} leverages the predictions of MASt3R\cite{mast3r} for both tracking and dense mapping. ViSTA-SLAM\cite{vista-slam} introduces a lightweight symmetric two-view association network that jointly predicts relative camera poses and local point maps from image pairs. The emergence of VGGT\cite{vggt} enables feed-forward reconstruction from multiple views in a single forward pass. VGGT-SLAM\cite{vggt-slam} incrementally constructs a global map by aligning local submaps on the SL(4) manifold. VGGT-SLAM~2.0\cite{vggt-slam2.0} further improves submap alignment and introduces attention-based loop closure verification, producing a more accurate dense reconstruction.

To enable per-frame camera pose estimation, recent methods have explored different strategies. By combining traditional sparse visual odometry (VO) or visual SLAM with FFMs, HyVGGT-VO\cite{hyvggt-vo} first couples sparse VO and VGGT for real-time localization and dense mapping, while ScaRF-SLAM\cite{scarf-slam} adopts a decoupled architecture, separating feed-forward reconstruction from pose estimation and using the estimated pose from visual SLAM to maintain scale consistency across frames and submaps. By introducing geometric context attention with compact memory, LingBot-Map\cite{lingbot-map} enables dense streaming reconstruction, providing camera pose estimates for each incoming frame. LingBot-Map 2.0\cite{lingbotmap2.0} improves the geometric consistency of historical reconstructions by updating the geometric context.

Despite these advances, existing methods generally rely on pre-trained FFMs with fixed model parameters and lack an explicit mechanism to adapt the models to the target scenes, thereby limiting both the accuracy and the global consistency of the resulting reconstructed maps. In contrast, we present a dense monocular SLAM framework that integrates a sparse SLAM system, feed-forward local dense mapping, and online FFM adaptation. The sparse SLAM system provides real-time camera poses and reliable 3D landmarks. These estimates, together with the calibrated camera intrinsics, guide the online FFM adaptation to provide dense reconstructions with improved geometric accuracy and global consistency.

\begin{figure*}[t]
\centering
\includegraphics[width=0.90\textwidth]{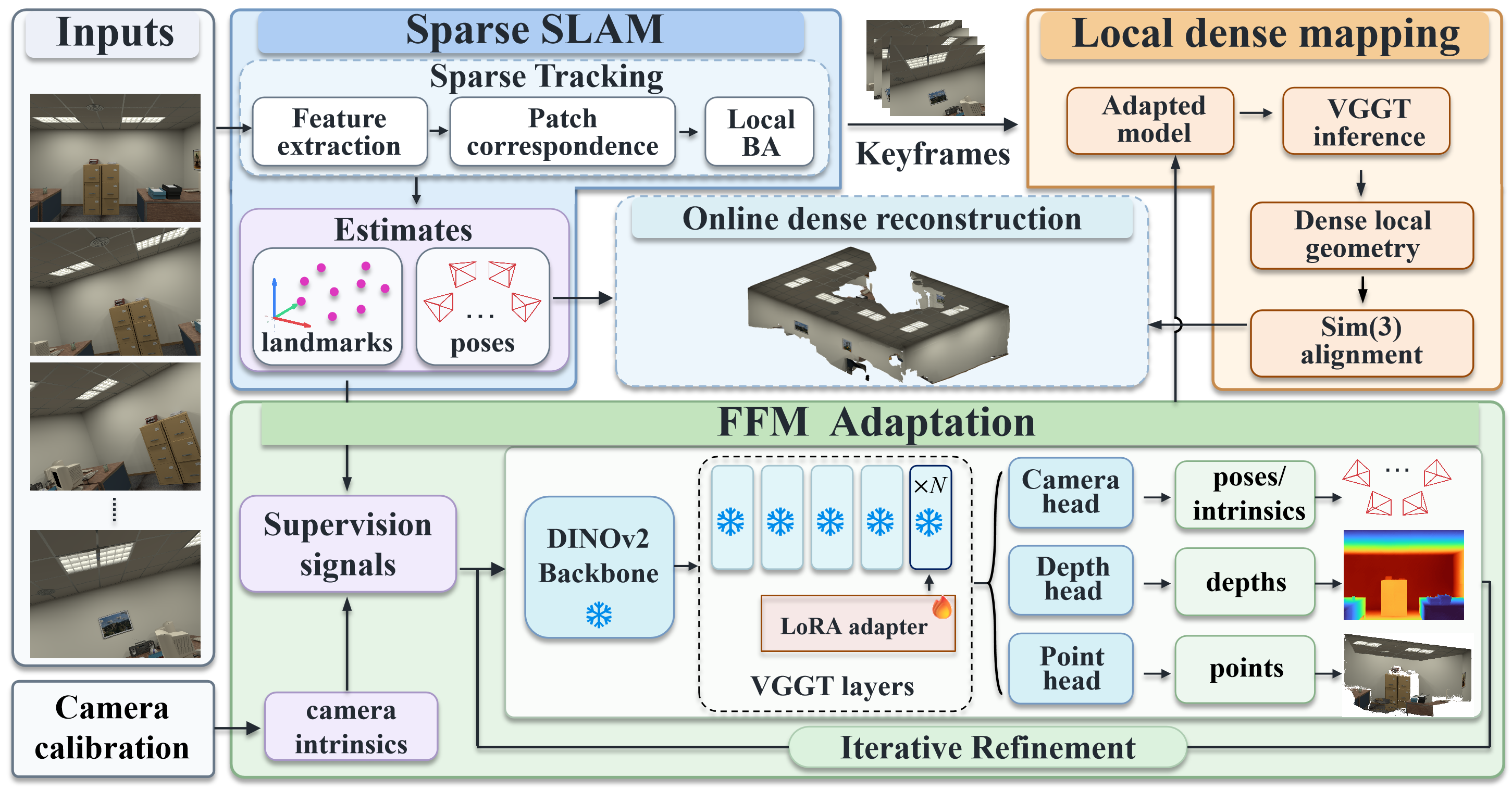}
\vspace{-1mm}
\caption{System overview. AdaFF-SLAM consists of three modules: a sparse SLAM module for real-time localization and sparse 3D reconstruction, a local dense mapping module for efficient online reconstruction using the updated FFM, and an FFM adaptation module for progressively refining the model.}
\label{fig:overview}
\vspace{-1mm}
\end{figure*}

\section{Methodology}


\subsection{System Overview} 
\label{sec:overview}
Our system consists of three complementary modules: sparse SLAM, local dense mapping, and FFM adaptation, as illustrated in Fig.~\ref{fig:overview}. We adopt DPVO\cite{dpvo} as the sparse SLAM module and VGGT\cite{vggt} as the FFM. The sparse SLAM module estimates camera poses and 3D landmarks, while selected keyframes are grouped into overlapping submaps for local dense mapping. Meanwhile, the SLAM estimates, together with camera intrinsics, provide supervision signals for updating the FFM across submaps.



\subsection{Sparse SLAM}
\label{sec:sparse slam}

The sparse SLAM module first performs feature extraction and establishes correspondences over patches across incoming frames. Based on these correspondences, local bundle adjustment (BA) is performed to jointly optimize camera poses and the 3D positions of tracked patches. The local BA is conducted in a sliding-window manner to maintain computational efficiency. As new frames arrive, older frames are progressively removed from the optimization window and are excluded from subsequent local BA. The resulting camera pose estimates and sparse 3D landmarks serve as supervision signals for FFM adaptation, as detailed in Sec.~\ref{sec:supervision}.

\subsection{Local Dense Mapping}
\label{sec:dense local mapping}


To provide dense scene geometry for robotics applications, such as obstacle avoidance and autonomous navigation, we perform efficient local reconstruction using the adapted FFM. Specifically, we use the keyframes selected by the sparse SLAM to construct submaps with overlapping observations. For each submap containing $N$ keyframes, we denote the corresponding keyframe images as $\mathbf I_i (i=1,\dots,N)$,
and apply VGGT\cite{vggt} to jointly predict camera intrinsics, camera poses, dense depth maps, and point maps. Since the predictions of VGGT are in different coordinate systems with the sparse SLAM estimates, we apply a Sim(3) transformation to align the predictions with the sparse SLAM estimates. Specifically, we first estimate the scale factor by aligning the FFM-predicted depth maps with sparse depth values derived from sparse SLAM. We then estimate the rotation from the corresponding FFM-predicted and SLAM-estimated camera rotations, followed by the estimation of the translation using the corresponding camera translations. Let $\mathbf f_\theta$ denote the model and $\mathbf S(\cdot)$ denote the Sim(3) transformation. After alignment, the predicted camera intrinsics, camera poses, depth maps, and point maps are denoted by $\hat {\mathbf K}_i$, $\hat {\mathbf R}_i$, $\hat {\mathbf t}_i$, $\hat {\mathbf D}_i$, and $\hat {\mathbf X}_i$, respectively, which can be expressed as follows:
\begin{equation}
 \{\hat {\mathbf R}_i,\hat {\mathbf t}_i,\hat {\mathbf K}_i,\hat {\mathbf D}_i,\hat {\mathbf X}_i\}_{i=1}^{N}
 =\mathbf S(\mathbf f_\theta(\mathbf I_1,\ldots,\mathbf I_N)).
 \label{eq:aligned prediction}
\end{equation}

Using the predicted camera intrinsics, the aligned camera poses and depth maps, we back-project the depth maps to generate local dense point clouds in the coordinate system of the sparse SLAM module.

\begin{table}[!t]
\caption{Comparison of local trajectory accuracy between sparse visual SLAM and pre-trained VGGT on three datasets. We report the average absolute trajectory error (ATE) (cm $\downarrow$) over submaps.}
\label{tab:localpose}
\centering\small
\begin{tabular}{lccc}
\toprule
\textbf{Method}&\textbf{Replica}&\textbf{ICL-NUIM}&\textbf{EuRoC} \\
\midrule
VGGT (pre-trained)\cite{vggt}&0.996&1.708&1.690\\
Sparse SLAM&\textbf{0.036}&\textbf{0.129}&\textbf{0.434}\\
\bottomrule
\end{tabular}
\vspace{-1.5mm}
\end{table}

\subsection{FFM adaptation}
\label{sec:ffm adaptation}
To adapt the FFM to the target scene, we derive geometric supervision from known camera intrinsics and sparse SLAM estimates, and progressively refine the model across submaps. We first introduce the loss terms and then describe how the model parameters are updated across submaps.

\subsubsection{\textbf{Supervision from Sparse SLAM}}
\label{sec:supervision}
Although FFMs can predict dense scene geometry from images in a single forward pass, pre-trained FFMs may not generalize to unseen scenes, resulting in inaccurate local geometry. Moreover, local maps predicted for consecutive submaps may exhibit geometric discrepancies, which can accumulate during map integration and lead to inconsistencies in the global map.

Compared with FFMs, sparse visual SLAM systems typically establish cross-view correspondences, incorporate multi-view geometric constraints, and iteratively optimize camera poses and 3D landmarks. Consequently, they generally provide more accurate local camera poses and reliable sparse 3D reconstruction. Moreover, the calibrated camera intrinsics are fixed throughout the sequence. Together, these geometric cues provide global information across submaps, thereby promoting global consistency in FFM predictions. For a submap with $N$ keyframes, the predictions of an FFM are aligned with the sparse SLAM estimates using the Sim(3) transformation in \eqref{eq:aligned prediction}. The loss terms are defined as follows.

\textbf{Intrinsic loss.}
We supervise the predicted camera intrinsics using the known intrinsics. Specifically, let $\hat\phi_{ia}$ and $\phi_{ia}$ denote the predicted and calibrated fields of view (FoV) along the two orthogonal directions $a\in\{x,y\}$, respectively. The intrinsic loss is defined as:
\begin{equation}
 \mathcal{L}_K=\frac{1}{2N}\sum_{i=1}^N\sum_{a\in\{x,y\}}
                   \rho(\hat\phi_{ia}-\phi_{ia}),
 \label{eq:calibration}
\end{equation}
where $\rho(\cdot)$ denotes the Huber robust kernel.

\textbf{Rotation loss.} 
We penalize the discrepancy between each aligned camera rotation $\hat {\mathbf R}_i$ and the rotation $\mathbf R_i$ estimated by the sparse SLAM. Let $\text{tr}(\cdot)$ denote the matrix trace, the rotation loss is defined as:

\begin{equation}
 \mathcal{L}_R=\frac{1}{N}\sum_{i=1}^N\arccos\!\left(
              \frac{\text{tr}(\mathbf R_i^\top\hat {\mathbf R_i})-1}{2}\right).
 \label{eq:rotationloss}
\end{equation}

\textbf{Translation loss.}
We also constrain the camera translations by penalizing the differences between the aligned translation $\hat {\mathbf t}_i$ and the SLAM estimated translation $\mathbf t_i$.
\begin{equation}
 \mathcal{L}_t=\frac{1}{N}\sum_{i=1}^N\rho\!\left(
                    \|\hat {\mathbf t_i} - \mathbf t_i\|_2\right).
 \label{eq:translationloss}
\end{equation}

\begin{table*}[!t]
\vspace{-2mm}
\caption{Geometric reconstruction results on the Replica dataset\cite{replica}. CD is reported in cm ($\downarrow$), and F1-score in \% ($\uparrow$).}
\vspace{-1mm}
\label{tab:replica}
\centering\footnotesize
\setlength{\tabcolsep}{4pt}
\renewcommand{\arraystretch}{1.08}
\setlength{\extrarowheight}{0.3pt}
\setlength{\aboverulesep}{0pt}
\setlength{\belowrulesep}{0pt}

\newcommand{\ReconMethodWidth}{0.17\linewidth}
\newcommand{\ReconMetricWidth}{%
  \dimexpr(\linewidth-\ReconMethodWidth-18\tabcolsep-2\arrayrulewidth)/9\relax
}

\begin{tabular}{@{}
  >{\raggedright\arraybackslash}m{\ReconMethodWidth}|
  *{8}{>{\centering\arraybackslash}m{\ReconMetricWidth}}|
  >{\centering\arraybackslash}m{\ReconMetricWidth}
@{}}
\toprule
\multicolumn{1}{c}{\textbf{Method}} & \textbf{Room0} & \textbf{Room1} & \textbf{Room2} & \textbf{Office0} & \textbf{Office1} & \textbf{Office2} & \textbf{Office3} & \textbf{Office4} & \textbf{Mean} \\
\midrule
\multicolumn{10}{c}{\textbf{CD $\downarrow$ (cm)}} \\
\multicolumn{1}{c}{MASt3R-SLAM\cite{mast3r-slam}}       & 6.28 & 4.31 & 7.51 & 3.35 & 4.83 & 6.43 & 7.71 & 5.85 & 5.78 \\
\multicolumn{1}{c}{VGGT-SLAM\cite{vggt-slam}}         & 7.03 & 8.37 & 5.10 & 8.13 & 9.92 & 5.80 & 4.75 & 9.77 & 7.36 \\
\multicolumn{1}{c}{VGGT-SLAM 2.0\cite{vggt-slam2.0}}     & 3.84 & 6.14 & \textbf{3.62} & 4.07 & 4.26 & 4.40 & 4.45 & 4.55 & 4.42 \\
\multicolumn{1}{c}{ScaRF-SLAM\cite{scarf-slam}} & 7.67 & 6.61 & 6.60 & 3.63 & 7.95 & 12.17 & 8.06 & 5.10 & 7.22 \\
\multicolumn{1}{c}{HyVGGT-VO\cite{hyvggt-vo}}         & 5.38 & 4.46 & 5.84 & 6.95 & 14.05 & 8.51 & 8.11 & 51.56 & 13.11 \\
\multicolumn{1}{c}{LingBot-Map\cite{lingbot-map}}       & 5.00 & 5.24 & 4.85 & 4.07 & 8.40 & 4.92 & 5.21 & 4.38 & 5.26 \\
\multicolumn{1}{c}{LingBot-Map~2.0\cite{lingbotmap2.0}}       & 4.08 & 3.63 & 4.88 & 3.35 & 4.53 & 4.74 & 3.65 & \textbf{3.63} & 4.06 \\
\midrule
\multicolumn{1}{c}{\textbf{Ours}} & \textbf{3.29} & \textbf{3.06} & 4.89 & \textbf{1.90} & \textbf{2.76} & \textbf{3.63} & \textbf{3.70} & 3.80 & \textbf{3.38} \\
\midrule
\multicolumn{10}{c}{\textbf{F1-score $\uparrow$ (\%)}} \\
\multicolumn{1}{c}{MASt3R-SLAM\cite{mast3r-slam}}       & 80.45 & 79.86 & 75.89 & 79.91 & 79.51 & 72.64 & 59.72 & 73.18 & 75.15 \\
\multicolumn{1}{c}{VGGT-SLAM\cite{vggt-slam}}         & 53.23 & 46.26 & 66.41 & 45.32 & 32.27 & 65.38 & 72.70 & 39.21 & 52.60 \\
\multicolumn{1}{c}{VGGT-SLAM 2.0\cite{vggt-slam2.0}}      & 81.77 & 50.26 & 82.31 & 66.75 & 74.76 & 77.22 & 76.81 & 74.02 & 72.99 \\
\multicolumn{1}{c}{ScaRF-SLAM\cite{scarf-slam}} & 76.50 & 79.33 & 77.22 & 83.54 & 71.17 & 68.52 & 71.54 & 81.14 & 76.12 \\
\multicolumn{1}{c}{HyVGGT-VO\cite{hyvggt-vo}}         & 72.67 & 71.30 & 77.36 & 57.96 & 26.91 & 66.63 & 66.26 & 22.42 & 57.69 \\
\multicolumn{1}{c}{LingBot-Map\cite{lingbot-map}}       & 57.65 & 56.27 & 59.09 & 65.08 & 46.49 & 64.96 & 60.00 & 67.09 & 59.58 \\
\multicolumn{1}{c}{LingBot-Map~2.0\cite{lingbotmap2.0}}       & 71.73 & 75.09 & 62.42 & 70.90 & 64.64 & 67.04 & 77.82 & 78.64 & 71.04 \\
\midrule
\multicolumn{1}{c}{\textbf{Ours}} & \textbf{88.47} & \textbf{90.01} & \textbf{86.51} & \textbf{94.34} & \textbf{88.77} & \textbf{87.55} & \textbf{84.99} & \textbf{86.98} & \textbf{88.45} \\
\bottomrule
\end{tabular}
\vspace{-2.5mm}
\end{table*}

\textbf{Depth loss.}
Let $\Omega_i$ denote the set of pixels in keyframe $i$ with valid depth values derived from the sparse 3D landmarks. For each pixel $\mathbf{u}\in\Omega_i$, we measure the depth discrepancy between the aligned depth prediction $\hat{\mathbf D}_i(\mathbf{u})$ and the depth $\mathbf D_i(\mathbf{u})$ from the sparse SLAM using a log ratio:
\begin{equation}
 \mathcal{L}_D=\frac{1}{N}\sum_{i=1}^N
 \frac{1}{|\Omega_i|}\sum_{\mathbf{u}\in\Omega_i}
 \rho\!\left(\log\frac{\hat {\mathbf D_i}(\mathbf{u})}{\mathbf D_i(\mathbf{u})}\right).
 \label{eq:depthloss}
\end{equation}

\textbf{Point loss.}
We also constrain the aligned point map $\hat {\mathbf X}_i(\mathbf{u})$ with the sparse 3D landmarks $\mathbf X_i(\mathbf{u})$ estimated by the sparse SLAM. To reduce the influence of scene scale, we normalize the residual by the median depth $d_{m}$ of all valid sparse depth estimates from the sparse SLAM within the submap:
\begin{equation}
 \mathcal{L}_X=\frac{1}{N}\sum_{i=1}^N
 \frac{1}{|\Omega_i|}\sum_{\mathbf{u}\in\Omega_i}
 \rho\!\left(\frac{\|\hat {\mathbf X_i}(\mathbf{u})-\mathbf X_i(\mathbf{u})\|_2}{d_m}\right).
 \label{eq:pointloss}
\end{equation}

Finally, the overall loss is computed as:
\begin{equation}
\mathcal{L}=\lambda_R\mathcal{L}_R+\lambda_t\mathcal{L}_t+\lambda_K\mathcal{L}_K
                  +\lambda_D\mathcal{L}_D+\lambda_X\mathcal{L}_X,
 \label{eq:overall loss}
\end{equation}
where $\lambda_R$, $\lambda_t$, $\lambda_K$, $\lambda_D$, and $\lambda_X$ denote the weights of the respective loss terms.


\begin{figure}[t]
\centering
\includegraphics[width=0.49\textwidth]{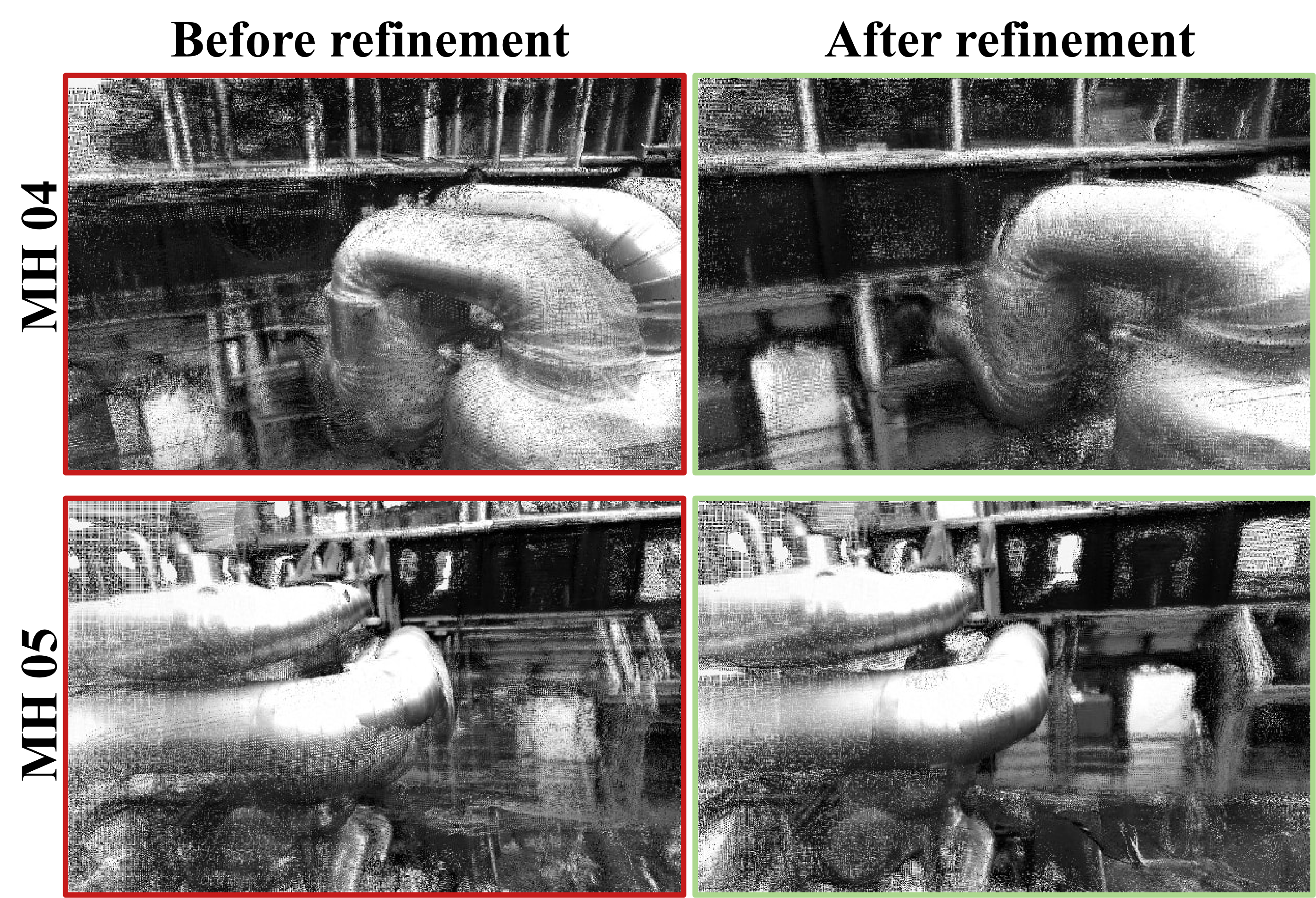}
\caption{Qualitative comparison of local reconstruction before and after the proposed FFM adaptation module on the MH~04 and MH~05 sequences of the EuRoC MAV dataset. The proposed FFM adaptation substantially reduces layering artifacts and leads to improved global consistency.}
\label{fig:euroc}
\vspace{-3mm}
\end{figure}

\subsubsection{\textbf{Progressive FFM Adaptation}}
\label{sec:progressive FFM adaptation}
To improve local reconstruction accuracy and global consistency, we refine the VGGT model using the supervision described in Sec.~\ref{sec:supervision} for each submap. As described in Sec.~\ref{sec:sparse slam}, the sparse SLAM performs local bundle adjustment within a sliding window. Once all keyframes of a submap have been removed from the window, the FFM adaptation module is triggered.



We employ LoRA to enable parameter-efficient fine-tuning. Specifically, for a pre-trained weight matrix $\mathbf W_0$, LoRA parameterizes the weight update using two trainable low-rank matrices $\mathbf A$ and $\mathbf B$, yielding the adapted weight $\mathbf W$ as follows:
\begin{equation}
    \mathbf W=\mathbf W_0+\frac{\alpha}{r}\mathbf B\mathbf A,
\end{equation}
where $r$ denotes the rank of the low-rank decomposition and $\alpha$ is a scaling factor.

Motivated by \cite{fin3r}, we insert the LoRA adapters into the frame-attention and global-attention layers of the $4$th–$23$rd blocks of the VGGT aggregator. The rank $r$ and scaling factor $\alpha$ are set to 8 and 16, respectively.


For the first submap, the matrix $\mathbf A$ is initialized using Kaiming uniform initialization\cite{kaiming} and $\mathbf B$ is initialized to zero. At each optimization iteration within a submap, we predict the local geometry using the updated model parameters and align the predictions to the SLAM estimates. The aligned predictions are then evaluated against the geometric supervision signals introduced in Sec.~\ref{sec:supervision}, and the overall loss is used to update the LoRA parameters in $\mathbf A$ and $\mathbf B$.

After adaptation for each submap, we use the updated model to re-predict the camera poses and scene geometry, which are then aligned to the SLAM estimates to obtain the refined local point clouds. The updated model is subsequently employed for online dense mapping and further adaptation on subsequent submaps, allowing geometric knowledge from previous submaps to benefit future reconstructions.

\section{Experiments}

\subsection{Experimental Setup}
\label{sec:setup}
We conduct all experiments on a workstation with an Intel Xeon Gold CPU and a single NVIDIA RTX 4090 GPU with 24~GB of memory.

During all experiments, we set the loss weights in \eqref{eq:overall loss} as: $\lambda_R=\lambda_t=\lambda_K=\lambda_X=1$ and $\lambda_D=0.1$. Each submap contains $N=8$ keyframes. For each submap, we optimize the LoRA adapters for up to 30 iterations using the AdamW optimizer\cite{adamW}, with an initial learning rate of $10^{-4}$, a minimum learning rate of $10^{-5}$, coefficients $(0.9,0.95)$, and a weight decay of 0.01.

To evaluate our method, we conduct experiments on two synthetic datasets Replica\cite{replica} and ICL-NUIM\cite{icl-nuim}, and a real-world dataset EuRoC MAV\cite{euroc}. Replica is a synthetic indoor dataset comprising eight sequences with ground-truth meshes. ICL-NUIM is a more challenging dataset for FFMs with eight synthetic sequences, each containing abundant repetitive textures. EuRoC MAV is a widely used real-world dataset for SLAM evaluation without ground-truth dense geometry. Accordingly, we quantitatively evaluate the quality of geometric reconstruction on the Replica and ICL-NUIM datasets, while qualitatively assessing our method on the EuRoC MAV dataset.

\begin{table*}[!t]
\caption{Geometric reconstruction results on the ICL-NUIM dataset\cite{icl-nuim}. CD is reported in cm ($\downarrow$), and F1-score in \% ($\uparrow$).}
\label{tab:icl}
\centering\footnotesize
\setlength{\tabcolsep}{4pt}
\renewcommand{\arraystretch}{1.08}
\setlength{\extrarowheight}{0.3pt}
\setlength{\aboverulesep}{0pt}
\setlength{\belowrulesep}{0pt}

\newcommand{\ReconMethodWidth}{0.17\linewidth}
\newcommand{\ReconMetricWidth}{%
  \dimexpr(\linewidth-\ReconMethodWidth-18\tabcolsep-2\arrayrulewidth)/9\relax
}

\begin{tabular}{@{}
  >{\raggedright\arraybackslash}m{\ReconMethodWidth}|
  *{8}{>{\centering\arraybackslash}m{\ReconMetricWidth}}|
  >{\centering\arraybackslash}m{\ReconMetricWidth}
@{}}
\toprule
\multicolumn{1}{c}{\textbf{Method}} & \textbf{Living0} & \textbf{Living1} & \textbf{Living2} & \textbf{Living3} & \textbf{Office0} & \textbf{Office1} & \textbf{Office2} & \textbf{Office3} & \textbf{Mean} \\
\midrule
\multicolumn{10}{c}{\textbf{CD $\downarrow$ (cm)}} \\
\multicolumn{1}{c}{MASt3R-SLAM\cite{mast3r-slam}}       & 10.48 & 9.29 & 3.45 & 3.03 & \textbf{3.64} & 8.91 & \textbf{3.74} & 4.03 & 5.82 \\
\multicolumn{1}{c}{VGGT-SLAM\cite{vggt-slam}}         & 41.30 & 23.87 & 16.92 & 19.93 & 13.87 & 30.06 & 13.03 & 80.86 & 29.98 \\
\multicolumn{1}{c}{VGGT-SLAM 2.0\cite{vggt-slam2.0}}     & 25.97 & 26.49 & 18.91 & 10.15 & 12.52 & 22.12 & 6.89 & 18.40 & 17.68 \\
\multicolumn{1}{c}{ScaRF-SLAM\cite{scarf-slam}} & 17.94 & 14.84 & 5.57 & 5.90 & 10.37 & 7.76 & 23.20 & 9.78 & 11.92 \\
\multicolumn{1}{c}{HyVGGT-VO\cite{hyvggt-vo}}         & 62.84 & 29.50 & 39.12 & 23.39 & 31.99 & 37.76 & 54.00 & 11.51 & 36.26 \\
\multicolumn{1}{c}{LingBot-Map\cite{lingbot-map}}       & 9.11 & 72.79 & 5.03 & 10.30 & 10.97 & 19.19 & 5.22 & 3.72 & 17.04 \\
\multicolumn{1}{c}{LingBot-Map~2.0\cite{lingbotmap2.0}}   & 6.15 & 22.20 & 12.36 & 7.44 & 6.62 & 9.89 & 4.38 & 10.55 & 9.95 \\
\midrule
\multicolumn{1}{c}{\textbf{Ours}} & \textbf{2.45} & \textbf{5.87} & \textbf{2.93} & \textbf{2.58} & 3.87 & \textbf{3.31} & 4.98 & \textbf{2.79} & \textbf{3.60} \\
\midrule
\multicolumn{10}{c}{\textbf{F1-score $\uparrow$ (\%)}} \\
\multicolumn{1}{c}{MASt3R-SLAM\cite{mast3r-slam}}      & 78.88 & 31.97 & 83.84 & 87.30 & \textbf{80.18} & 44.13 & \textbf{79.72} & 77.10 & 70.39 \\
\multicolumn{1}{c}{VGGT-SLAM\cite{vggt-slam}}         & 8.20 & 14.96 & 18.31 & 19.88 & 21.89 & 17.50 & 48.19 & 0.05 & 18.62 \\
\multicolumn{1}{c}{VGGT-SLAM 2.0\cite{vggt-slam2.0}}     & 18.53 & 12.04 & 14.27 & 47.30 & 26.15 & 19.07 & 48.78 & 28.42 & 26.82 \\
\multicolumn{1}{c}{ScaRF-SLAM\cite{scarf-slam}} & 69.12 & 22.50 & 85.22 & 85.44 & 71.67 & 81.87 & 59.51 & 74.32 & 68.71 \\
\multicolumn{1}{c}{HyVGGT-VO\cite{hyvggt-vo}}         & 5.80 & 10.38 & 2.96 & 19.04 & 16.55 & 11.77 & 24.64 & 38.74 & 16.24 \\
\multicolumn{1}{c}{LingBot-Map\cite{lingbot-map}}       & 39.64 & 1.55 & 63.68 & 40.06 & 28.14 & 14.90 & 55.00 & 64.76 & 38.47 \\
\multicolumn{1}{c}{LingBot-Map~2.0\cite{lingbotmap2.0}}   & 57.26 & 18.24 & 21.01 & 52.01 & 45.85 & 31.92 & 70.38 & 28.29 & 40.62 \\
\midrule
\multicolumn{1}{c}{\textbf{Ours}} & \textbf{92.70} & \textbf{65.03} & \textbf{91.22} & \textbf{96.17} & 75.70 & \textbf{86.69} & 69.60 & \textbf{88.44} & \textbf{83.19} \\

\bottomrule
\end{tabular}
\end{table*}

For the metrics, we report CD and F1-score for quantitative evaluation of geometric reconstruction quality, which provide complementary assessments. CD measures the average bidirectional distance between the reconstructed point cloud and the ground-truth point cloud, directly reflecting the errors of geometric reconstruction. F1-score is computed as the harmonic mean of precision and recall under a distance threshold of 5~cm.

For the baseline methods, we compare our method with seven representative approaches in three different paradigms of feed-forward-based dense monocular SLAM. The first group consists of MASt3R-SLAM\cite{mast3r-slam}, VGGT-SLAM\cite{vggt-slam}, and VGGT-SLAM 2.0\cite{vggt-slam2.0}, which utilize feed-forward geometric models for both tracking and mapping. The second group includes HyVGGT-VO\cite{hyvggt-vo} and ScaRF-SLAM\cite{scarf-slam}, which integrate sparse visual tracking with feed-forward reconstruction to combine reliable pose estimation with dense mapping. Notably, since ScaRF-SLAM does not explicitly specify a sparse visual SLAM, we adopt the same sparse visual SLAM as our system for a fair comparison. We also include LingBot-Map\cite{lingbot-map} and LingBot-Map~2.0\cite{lingbotmap2.0}, which are representative streaming reconstruction methods.

\subsection{Local Pose Supervision}
\label{sec:localpose}
In our method, estimates from sparse visual SLAM serve as geometric supervision for feed-forward reconstruction. To validate the reliability of these estimates, we evaluate the accuracy of the camera poses in the local submap estimated by the sparse SLAM and the pre-trained FFM. For each submap, both estimated local trajectories are independently aligned with the corresponding ground-truth trajectory using a Sim(3) transformation. We then compute the local ATE and report the mean results on the three datasets.

As shown in Table~\ref{tab:localpose}, the sparse visual SLAM consistently achieves a substantially lower ATE than VGGT across all three datasets. Specifically, the mean ATE decreases from 0.996 to 0.036~cm on the Replica dataset, from 1.708 to 0.129~cm on the ICL-NUIM dataset, and from 1.690 to 0.434~cm on the EuRoC MAV dataset. These results demonstrate that sparse SLAM provides more accurate local camera pose estimates than feed-forward predictions, which can be used to supervise the adaptation of FFMs.

\begin{table}[!t]
\caption{The geometric reconstruction quality in local submaps before and after the proposed FFM adaptation. Results are averaged over submaps across the sequences.}
\label{tab:local}
\centering\footnotesize
\setlength{\tabcolsep}{2.5pt}
\begin{tabular}{lcccc}
\toprule
&\multicolumn{2}{c}{\textbf{Replica}\cite{replica}}&\multicolumn{2}{c}{\textbf{ICL-NUIM}\cite{icl-nuim}}\\
\cmidrule(lr){2-3}\cmidrule(lr){4-5}
&\textbf{CD$\downarrow$(cm)}&\textbf{F1-score$\uparrow$(\%)}&\textbf{CD$\downarrow$(cm)}&\textbf{F1-score$\uparrow$(\%)} \\
\midrule
Before adaptation & 4.19 & 85.75 & 5.35 & 75.67 \\
After adaptation & 3.69 & 89.74 & 4.86 & 79.99\\
\bottomrule
\end{tabular}
\end{table}

\begin{figure}[t]
\centering
\includegraphics[width=0.48\textwidth]{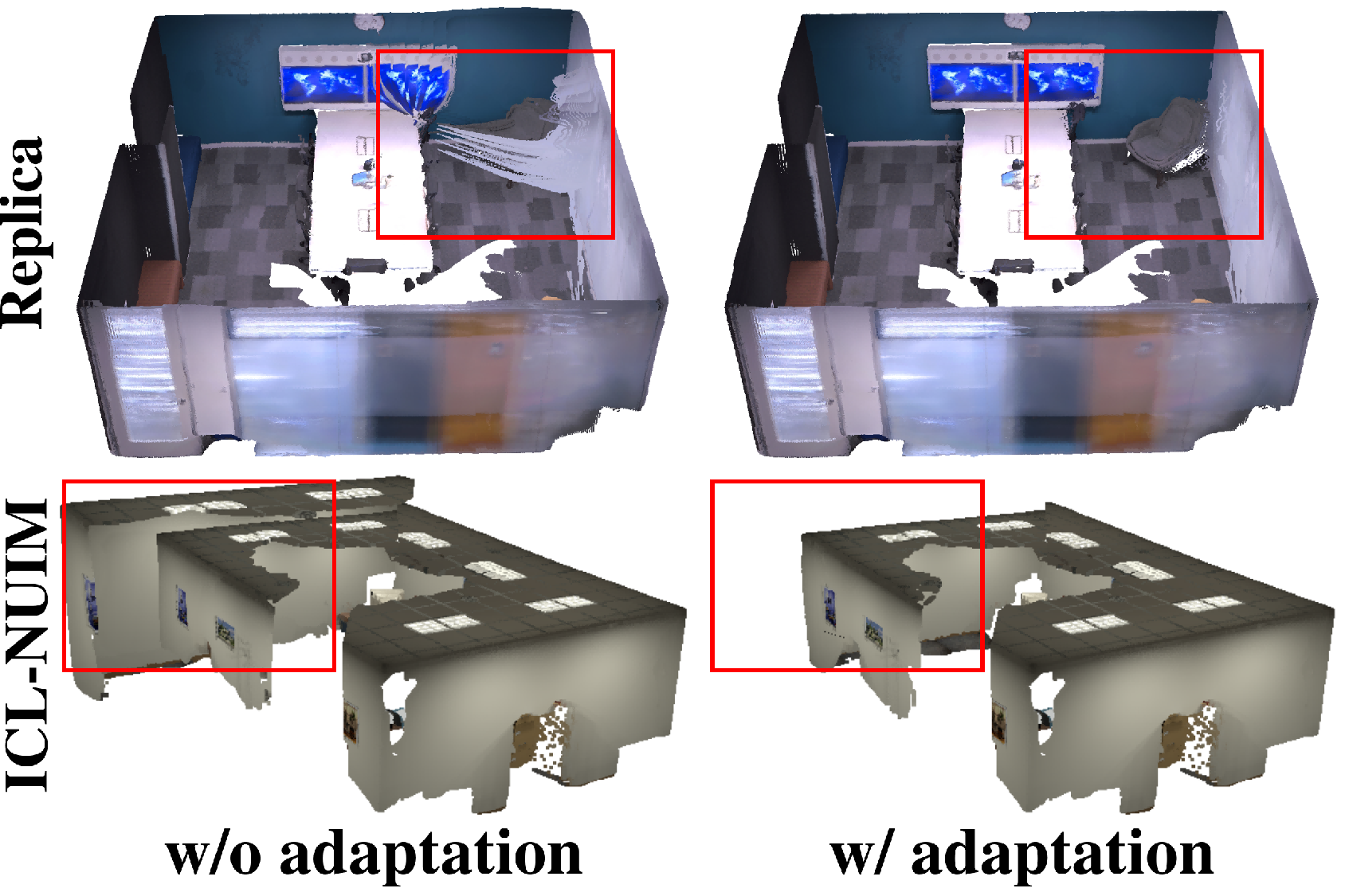}
\caption{Qualitative comparison of online reconstructions with and without the proposed FFM adaptation module. The progressively adapted model produces more geometrically consistent reconstructions during online mapping.}
\label{fig:online}
\vspace{-2mm}
\end{figure}

\begin{table}[!t]
\caption{Ablation study of loss terms on the ICL-NUIM dataset\cite{icl-nuim}.}
\label{tab:lossablation}
\centering\footnotesize
\setlength{\tabcolsep}{10pt}
\begin{tabular}{lrr}
\toprule
\textbf{Loss terms}&\textbf{CD$\downarrow$ (cm)}&\textbf{F1-score$\uparrow$ (\%)} \\
\midrule
\multicolumn{3}{l}{\textbf{Pose supervision}}\\
w/o Rotation loss $\mathcal L_R$ & 3.62 & 82.38\\
w/o Translation loss $\mathcal L_t$ & 3.70 & 82.63\\
\midrule
\multicolumn{3}{l}{\textbf{Intrinsic supervision}}\\
w/o Intrinsic loss $\mathcal L_K$ & 3.66 & 82.44\\
\midrule
\multicolumn{3}{l}{\textbf{Sparse landmark supervision}}\\
w/o Depth loss $\mathcal L_D$ & 3.62 & 82.76\\
w/o Point loss $\mathcal L_X$ & 3.86 & 82.36\\
\midrule
\textbf{Full (Ours)} & \textbf{3.60} & \textbf{83.19}\\
\bottomrule
\end{tabular}
\vspace{-2mm}
\end{table}

\begin{figure*}[t]
\centering
\includegraphics[width=0.90\textwidth]{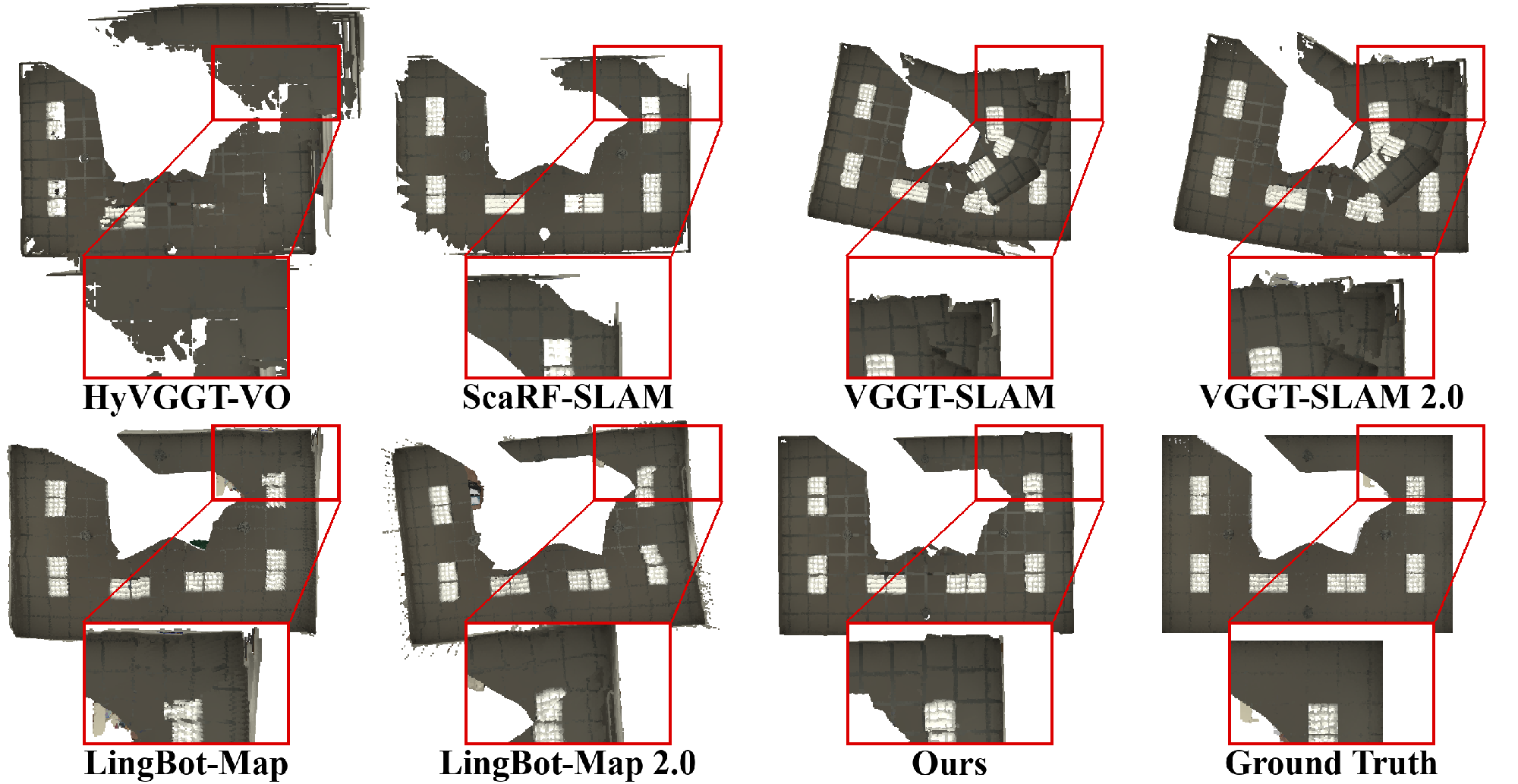}
\vspace{-1.5mm}
\caption{Qualitative comparison of dense reconstruction under challenging repetitive texture on the ICL-NUIM dataset\cite{icl-nuim}. Red boxes indicate the regions shown in the enlarged views. Compared with the baseline methods, AdaFF-SLAM generates more accurate reconstructions.}
\label{fig:icl}
\vspace{-2mm}
\end{figure*}

\subsection{Geometric Reconstruction Quality}
\label{sec:quality}
For geometric evaluation, we align the reconstructed point clouds to the ground truth using the Sim(3) transformations obtained from camera trajectory alignment, without further point-level registration, such as iterative closest point (ICP)\cite{icp}. Following VGGT-SLAM 2.0, we retain the top 75\% of points according to their confidence scores in each submap.

Table~\ref{tab:replica} illustrates the quantitative results on Replica. Our method achieves the best overall performance in both metrics, with a mean CD of 3.38 cm and an F1-score of 88.45\%. Compared with LingBot-Map~2.0, the strongest baseline in CD, our method reduces the error by 16.75\%. Meanwhile, it improves the F1-score by 16.20\% over ScaRF-SLAM, which achieves the best F1-score among the baselines.

Table~\ref{tab:icl} illustrates the quantitative results on the ICL-NUIM dataset. Our method also achieves the best overall performance, obtaining a mean CD of 3.60 cm and an F1-score of 83.19\%. Compared with MASt3R-SLAM, the strongest baseline on both metrics, our method reduces CD by 38.14\% and improves F1-score by 18.18\%. Notably, the large repetitive regions in ICL-NUIM raise additional challenges for FFMs, causing most baseline methods to exhibit substantial degradation, as shown in Fig.~\ref{fig:icl}.

\begin{table}[!t]
\caption{Ablation study of LoRA rank, trainable components and adapter placement across VGGT aggregator blocks on the ICL-NUIM dataset\cite{icl-nuim}.}
\label{tab:capacity}
\centering\footnotesize
\setlength{\tabcolsep}{10pt}
\begin{tabular}{lrr}
\toprule
\textbf{Configuration}&\textbf{CD$\downarrow$ (cm)}&\textbf{F1-score$\uparrow$ (\%)}\\
\midrule
\multicolumn{3}{l}{\textbf{LoRA rank}}\\
$r=4$ & 3.66 & 82.77\\
$r=16$ & 3.77 & 81.77\\
$r=32$ & 3.65 & 81.08\\
$r=64$ & 4.00 & 78.65\\
\textbf{$r=8$ (Ours)} & \textbf{3.60} & \textbf{83.19}\\
\midrule
\multicolumn{3}{l}{\textbf{Trainable components of VGGT}} \\
Base (pre-trained) & 6.21 & 75.95 \\
+ Camera head & 6.76 & 75.81 \\
+ Depth head & 4.60 & 75.05 \\
\textbf{+ Aggregator (Ours)} & \textbf{3.60} & \textbf{83.19} \\
\midrule
\multicolumn{3}{l}{\textbf{Trainable blocks of aggregator}}\\
$\{4,11,17,23\}$ & 4.03 & 79.75\\
$[11,23]$ & 3.79 & 81.74\\
$\{4\}\cup[11,23]$ & 3.74 & 81.85\\
$[0,23]$ & 3.64 & 82.63\\
\textbf{$[4,23]$ (Ours)} & \textbf{3.60} & \textbf{83.19}\\
\bottomrule
\end{tabular}
\vspace{-1.5mm}
\end{table}

To evaluate the effectiveness of FFM adaptation in refining local reconstructions, Table~\ref{tab:local} compares the geometric reconstruction quality before and after adaptation. The results are averaged over submaps within each sequence. On the Replica dataset, FFM adaptation reduces the mean CD from 4.19 to 3.69~cm, and improves the F1-score from 85.75 to 89.74\%. On the ICL-NUIM dataset, the mean CD decreases from 5.35 to 4.86~cm, while the F1-score improves from 75.67 to 79.99\%. Qualitative results on the real-world EuRoC MAV dataset further demonstrate that model adaptation substantially reduces layering artifacts and improves geometric consistency, as shown in Fig.~\ref{fig:euroc}.

Besides refining individual submaps, the FFM adaptation module also benefits the online mapping of subsequent submaps. To assess this effect, we compare online reconstructions generated using the progressively updated model with those obtained using the pre-trained model. As shown in Fig.~\ref{fig:online}, the adapted model produces more geometrically consistent reconstructions during online mapping.

\subsection{Ablation Study}
\label{sec:ablation}
We conduct ablation experiments on the ICL-NUIM dataset across the eight sequences and report the average results of these sequences.

\begin{table}[!t]
\caption{Runtime analysis of each module.}
\label{tab:runtime}
\centering\footnotesize
\setlength{\tabcolsep}{1.5pt}
\begin{tabular}{cccc}
\toprule
\textbf{Module} & \textbf{Process} & \textbf{Time (ms)} & \textbf{GPU memory (MB)}\\
\midrule
\multirow{3}{*}{Sparse SLAM}
& Feature extraction & 10.56 & 33.55\\
& Patch matching & 27.06 & 191.31\\
& Local BA & 2.53 & 1.08\\
\midrule
\multirow{2}{*}{Local dense mapping} 
& VGGT inference & 1565.50 & 2475.58 \\
& Sim(3) alignment & 4.30 & -- \\
\midrule
\multirow{3}{*}{FFM adaptation}
& VGGT inference & 981.09 & 4107.45\\
& Loss calculation & 32.14 & 0.50\\
& Backward pass & 1646.43 & 6364.89\\
\bottomrule
\end{tabular}
\vspace{-2mm}
\end{table}

Table~\ref{tab:lossablation} illustrates the effects of individual loss terms. For the contribution of individual loss terms, removing any loss term degrades the reconstruction quality, with the removal of point loss causing the largest increase in CD, from 3.60 to 3.86~cm. The rotation and translation losses also play important roles in constraining camera poses, while the depth and intrinsic losses provide additional geometric constraints.

Table~\ref{tab:capacity} illustrates the ablation results on the LoRA rank, trainable components in VGGT, and adapter placement across the VGGT aggregator blocks. For the LoRA ranks, $r=8$ achieves the best performance in both CD and F1-score, while smaller and larger ranks lead to degraded reconstruction quality. Compared with fine-tuning the prediction heads, refining the VGGT aggregator yields substantially better reconstruction quality. To further determine the scope of adaptation within the VGGT aggregator, we evaluate different subsets of blocks, considering that the prediction heads utilize features from the 4th, 11th, 17th, and 23rd blocks. The results show that inserting LoRA adapters into the 4th–23rd blocks achieves the best performance. Adapting fewer blocks limits the effectiveness of adaptation, whereas adapting all blocks provides no further improvement.

\subsection{Runtime Analysis}
\label{sec:runtime}
Table~\ref{tab:runtime} reports the runtime and GPU memory consumption of each module. The sparse SLAM takes 40.15 ms per frame in total, enabling real-time camera pose estimation. The local dense mapping module is dominated by VGGT inference. The FFM adaptation module requires additional computation, primarily from the forward and backward passes. The difference in VGGT inference time stems from asynchronous execution, as local mapping overlaps with adaptation, whereas adaptation may run independently.

\section{Conclusion}
In this work, we present AdaFF-SLAM, a dense monocular SLAM framework that performs online adaptation of an FFM to improve the accuracy and global consistency of dense reconstruction. Our framework integrates three modules to achieve real-time localization, efficient local dense mapping, and online FFM adaptation. We exploit known camera intrinsics, estimated camera poses, and sparse 3D landmarks as complementary geometric supervision signals and employ LoRA for efficient model adaptation. Through sequential adaptation across submaps, the FFM progressively adapts to the target scene, improving the accuracy and global consistency of the reconstructed maps. Extensive experiments demonstrate that AdaFF-SLAM outperforms SOTA methods in reconstruction quality, reducing the average CD by 16.75\% and 38.14\% and improving the average F1-score by 16.20\% and 18.18\% on Replica and ICL-NUIM. Qualitative results on EuRoC further demonstrate the effectiveness of our framework in real-world environments.

\vspace{-0.2mm}

\bibliographystyle{IEEEtran}
\bibliography{ref}
\end{document}